\documentclass[preprint,12pt]{elsarticle}
\usepackage{ae}
\usepackage{amsmath,amssymb,booktabs,graphicx,url}
\usepackage{capt-of}
\usepackage{setspace}
\makeatletter
\let\ps@pprintTitle\ps@plain
\makeatother
\begin{document}
\begin{frontmatter}
\title{Optimum-Path Forest-Guided Initialization for Dynamic Sparse Restricted Boltzmann Machines}
\author{Jo\~ao Paulo Papa\corref{cor1}}
\ead{joao.papa@unesp.br}
\cortext[cor1]{Corresponding author.}
\affiliation{organization={Department of Computing, S\~ao Paulo State University (UNESP)},city={Bauru},state={S\~ao Paulo},country={Brazil}}
\begin{abstract}
The performance of sparse Restricted Boltzmann Machines (RBMs) depends not only on the number of active parameters, but also on how visible--hidden connections are initialized and subsequently adapted. We introduce OPF-RigL, which constructs an initial bipartite connectivity mask from regions identified by the Optimum-Path Forest (OPF) and then applies magnitude-based pruning with gradient-informed regrowth. We examine the contribution of this initialization through paired experiments on MNIST, Fashion-MNIST, and EMNIST Balanced, using ten random seeds, 2,000 training examples, and an initial density of 50\%. Relative to an equally configured random-initialized RigL baseline, OPF-RigL reduces mean squared reconstruction error by 5.54\%, 4.95\%, and 4.26\%, respectively. A degree-preserving shuffled-mask control isolates the effect of edge placement from that of node degrees: OPF-RigL achieves lower reconstruction mean squared error and binary cross-entropy, as well as higher pseudo-log-likelihood, in all 30 paired seed--dataset comparisons against this control. We further evaluate Network Connectivity Gradients (NCG), a recent sparse-RBM baseline. NCG produces lower reconstruction errors on all three datasets, whereas OPF-RigL attains higher pseudo-log-likelihood on Fashion-MNIST and EMNIST Balanced. In a single-seed MNIST clustering pilot, the OPF partition yields the highest pseudo-log-likelihood when feature relevance is computed on a common nearest-neighbor graph, ahead of DBSCAN, spectral clustering, and K-means. These results show that both the choice of partition and the arrangement of initial connections can affect the performance of sparse RBMs.
\end{abstract}
\end{frontmatter}
\section{Introduction}\label{sec:intro}
Restricted Boltzmann Machines (RBMs) are energy-based probabilistic models that describe interactions between visible and hidden variables using a bipartite graph. Their conditional independence structure supports approximate learning through contrastive divergence and has made RBMs useful for representation learning and generative modeling \cite{hinton2002training}. Conventional RBMs use a fully connected visible--hidden graph. Although this parameterization is straightforward, it assigns the same connectivity budget to all input features, regardless of the structure of the training distribution. Learning with a restricted set of connections therefore raises a fundamental question: can the available parameter budget be allocated more informatively before optimization begins?

Sparse RBMs replace the dense graph with a binary connectivity mask. Importantly, structural sparsity should be distinguished from regularization that encourages sparse hidden activations: only the former directly limits the number of trainable visible--hidden interactions. Previous studies have investigated network-inspired sparse RBM topologies, explicit structure learning, and gradient-based connectivity optimization \cite{mocanu2016topological,chen2017sparse,deOliveira2025NCG}. These results establish that connectivity is itself a meaningful modeling choice. They also motivate a more specific question: whether information extracted from relationships among training samples can provide a beneficial initial topology when the network is subsequently allowed to rewire.

The broader sparse-learning literature offers two complementary perspectives. Pruning-at-initialization approaches use sensitivity, gradient-flow, or synaptic-flow criteria to identify trainable sparse subnetworks \cite{lee2019snip,wang2020grasp,tanaka2020synflow}. Dynamic sparse training instead updates the active connection set during learning. Sparse evolutionary training and RigL demonstrate the potential of periodic pruning and regrowth while controlling the parameter budget \cite{mocanu2018scalable,evci2020rigging}. However, dynamic rewiring alone does not establish whether its starting topology should be random or informed by the data, nor whether the specific arrangement of that topology matters beyond its node-degree statistics.

Complementary research has employed metaheuristic optimization to configure energy-based and convolutional networks. Previous work considered model selection for discriminative RBMs \cite{PAPA201514}, parameter estimation for stacked RBMs, also known as Deep Belief Networks (DBNs) \cite{RosaEtAl2016DBN}, and dropout-rate selection in convolutional neural networks \cite{deRosa2018Dropout}. These studies optimize model configurations or regularization choices; they do not directly examine the persistence and structural specificity of a graph-informed connectivity mask under subsequent dynamic sparse training. Section~\ref{sec:related} discusses the closest connectivity-learning approaches in detail.

We investigate this problem using the Optimum-Path Forest (OPF), a graph-based framework developed for supervised pattern recognition \cite{PapaIJIST:09,PapaPR:12}, semi-supervised classification \cite{AmorimPR2016}, unsupervised clustering \cite{RochaIJIST:09}, and alternative path-connectivity formulations \cite{PapaPRL:17}. Unsupervised OPF partitions the training samples into rooted regions whose graph structure can be used to derive feature-relevance signals. We combine structural smoothness with regularized within-region variability to select visible features for each hidden unit under a fixed connectivity budget. The resulting mask provides a data-informed initialization, not a permanent constraint. During RBM learning, we adopt a RigL-inspired dynamic update \cite{evci2020rigging} that periodically prunes small-magnitude active weights and activates the same number of inactive connections with the largest gradient magnitudes, thereby preserving the sparsity budget. We refer to the resulting approach as \emph{OPF-RigL}.

Our central hypothesis is that the OPF-derived mask can act as an inductive bias in data-limited regimes, when gradients have had relatively few observations from which to reorganize a randomly initialized network. This advantage need not persist as the training set grows: with sufficient data, dynamic sparse learning may construct effective connectivity from an initially random mask. A second, distinct hypothesis concerns the source of any benefit. An OPF mask may differ from a random mask in its degree sequence as well as in the specific placement of its edges. To test whether the arrangement contains information beyond node degrees, we also construct a degree-preserving shuffled control by repeatedly switching edges without changing the visible- or hidden-unit degree sequences.

We evaluate these hypotheses on MNIST, Fashion-MNIST, and EMNIST Balanced with paired random seeds and matched parameter budgets. The controlled dynamic experiments include data-limited training subsets and compare OPF-RigL with randomly initialized RigL under the same rewiring fraction, rather than confounding initialization with differing topology-update rates. Reconstruction mean squared error (MSE), binary cross-entropy (BCE), and pseudo-log-likelihood (PLL) provide complementary empirical measures; in particular, reconstruction losses are not estimates of exact generative log-likelihood.

The main contributions of this work are: (i) an OPF-derived, region-informed initialization strategy for sparse RBM connectivity, integrated with RigL-style dynamic rewiring; (ii) a paired evaluation across three image datasets and multiple training-set regimes under matched sparsity and update settings; (iii) a degree-preserving structural-null experiment that isolates the contribution of edge arrangement from node degrees; and (iv) an empirical analysis of when graph-informed initialization is beneficial and when dynamically learned random initialization can close or reverse the gap. The remainder of the paper reviews relevant work, provides the theoretical background of OPF, RigL, and RBMs in Section~\ref{sec:background}, details the graph-informed mask and learning algorithm, and presents controlled experiments and limitations.
\section{Related work}\label{sec:related}
\subsection{Structural Sparsity in Restricted Boltzmann Machines}
Sparsity in RBMs can refer either to sparse activation patterns or to missing visible--hidden connections. These objectives are related but not equivalent: a sparsity penalty on hidden representations does not necessarily reduce the number of stored or trained weights. For example, class sparsity signatures have been incorporated into RBM regularization to improve learned representations for downstream discrimination \cite{sankaran2017cssrbm}. More recently, Yasuda and Sekimoto studied a Gaussian--discrete RBM with an adaptive sparse prior on its hidden layer, targeting activation regularization and overfitting rather than edge removal \cite{yasuda2025gdrbm}. Our work focuses instead on an explicitly binary connectivity mask with a fixed number of active weights.

Several studies have directly addressed sparse RBM connectivity. Mocanu et al. proposed sparse bipartite topologies informed by network-science properties, including scale-free structure and information about the data distribution \cite{mocanu2016topological}. Chen et al. investigated explicit structure learning in sparse Boltzmann machines for text analysis, selecting subsets of visible units for hidden variables \cite{chen2017sparse}. More recently, de Oliveira and Figueiredo introduced Network Connectivity Gradients (NCG), which jointly optimizes RBM parameters and connectivity through continuous connection-strength variables and network gradients \cite{deOliveira2025NCG}. These papers demonstrate that learning or designing the visible--hidden graph is not new in itself. OPF-RigL differs in using sample-level optimum-path regions to initialize the graph, allowing subsequent RigL-style adaptation, and evaluating the significance of the resulting edge arrangement through a degree-preserving control. We include a direct empirical comparison with the authors' original NCG implementation; importantly, its active-connection density is allowed to evolve, whereas RigL-style methods retain a fixed edge budget.

\subsection{Sparse Initialization and Dynamic Sparse Training}
Pruning at initialization selects sparse subnetworks using connection
sensitivity (SNIP), gradient flow (GraSP), or data-independent synaptic
flow (SynFlow) \cite{lee2019snip,wang2020grasp,tanaka2020synflow}.
The training procedure can substantially affect the performance of an
initial mask \cite{jaiswal2022anymask}. Dynamic methods revisit the mask
during optimization. Sparse evolutionary training replaces weak
connections, while RigL combines magnitude-based pruning with
gradient-guided growth \cite{mocanu2018scalable,evci2020rigging}.
Subsequent work has compared pruning criteria, formulated joint weight
and mask adaptation as bi-level optimization, and studied interactions
among initial connectivity, growth strategies, and sparsity levels
\cite{nowak2023fantastic,ji2024bidst,yildirim2024continual}.

Graph structure has informed spectral mask sampling, iso-FLOP sparse
transformations, and bipartite receptive fields for initialization and
regrowth \cite{hoang2023mask,thangarasa2024sparseift,zhang2025brain}.
Studies of structured kernels, optimization slowdowns, robustness,
and memory efficiency also show why nominal sparsity alone is an
incomplete measure of performance
\cite{tyagi2025dynadiag,adnan2026sparseopt,sulyok2026robustness,xiao2026smet}.
OPF-RigL derives its initial mask from unsupervised regions of the
training data and applies a fixed RigL-style update schedule to an
energy-based bipartite model. The degree-preserving control tests
whether the choice of initial visible--hidden pairs matters when the
edge budget and node degrees are held fixed.

\subsection{OPF and Optimization-Based Model Configuration}
The Optimum-Path Forest framework has been used in graph-based classification \cite{PapaIJIST:09,PapaPR:12}, unsupervised clustering \cite{RochaIJIST:09}, and formulations based on alternative connectivity criteria \cite{PapaPRL:17}. In the present work, its role is neither an RBM classifier nor a substitute for contrastive-divergence training. Rather, OPF supplies a partition of the training samples from which region-dependent relevance scores and a sparse visible--hidden mask are computed.

Related work has also used metaheuristics to select parameters in discriminative RBMs \cite{PAPA201514}, stacked RBMs/DBNs \cite{RosaEtAl2016DBN}, and convolutional-network dropout \cite{deRosa2018Dropout}. These studies motivate the broader use of data-driven model configuration but optimize different objects from the explicit connectivity mask studied here. Taken together, these lines of research locate the proposed contribution at the intersection of graph-derived sparse initialization, energy-based learning, and dynamic topology adaptation. The degree-preserving null comparison is designed to distinguish the effect of the particular OPF edge arrangement from gains attributable solely to graph degree statistics.
\section{Theoretical Background}\label{sec:background}
We summarize the two graph-related mechanisms underlying the proposed method:
the density-based optimum-path forest that organizes training observations into
regions, and the dynamic sparse training rule that modifies a fixed-budget
connectivity mask. We then recall the energy-based RBM formulation to establish
how both mechanisms interact with visible--hidden weights.

\subsection{Unsupervised Optimum-Path Forest}\label{subsec:background-opf}
Let $\mathcal X=\{\mathbf x_1,\ldots,\mathbf x_n\}\subset\mathbb R^d$ be
an unlabeled dataset and $G_k=(V,\mathcal E_k)$ its $k$-nearest-neighbor
graph. Each vertex represents a sample and each edge is assigned a distance
$w(u,v)=d(\mathbf x_u,\mathbf x_v)$. A nonnegative density estimate
$\rho(v)$ is computed from the neighborhood of each vertex, e.g., with a
Gaussian kernel over neighbor distances. The unsupervised OPF then seeks paths
with high \emph{minimum vertex density}, starting from density maxima
\cite{RochaIJIST:09}. This criterion differs fundamentally from the minimax
\emph{edge-distance} criterion used by supervised OPF variants
\cite{PapaIJIST:09}.

\begin{figure}[t]
\centering
\includegraphics[width=\linewidth]{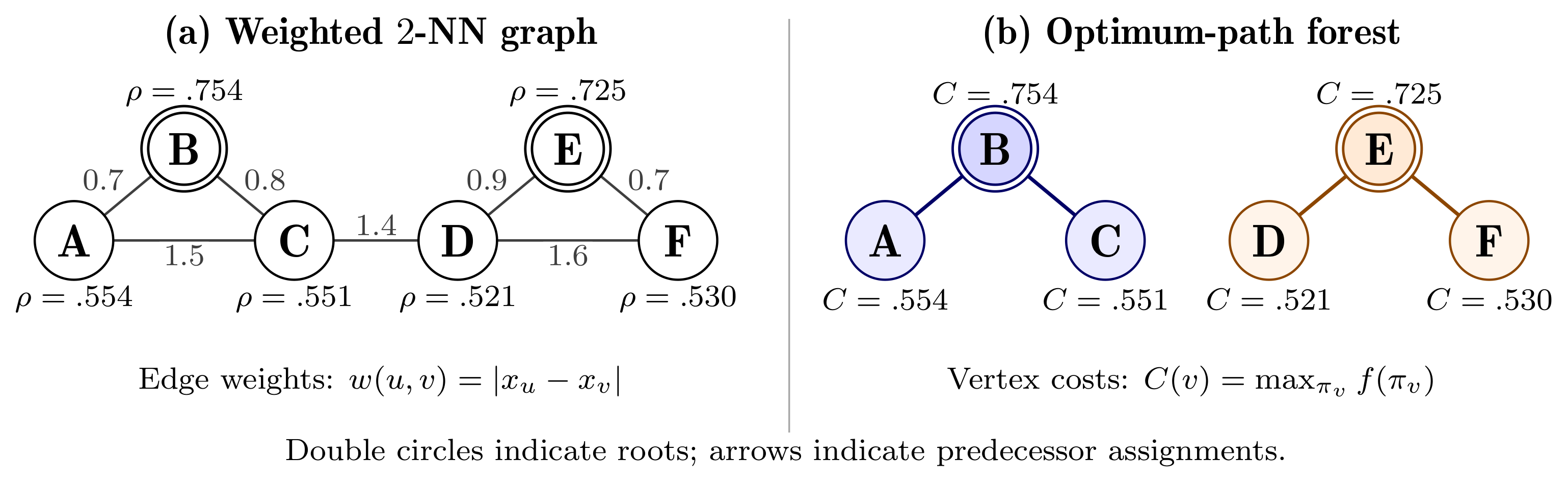}
\caption{Illustrative unsupervised OPF computation for six one-dimensional
samples and $k=2$. (a) Undirected nearest-neighbor graph with Euclidean edge
distances and vertex densities from Equation~\eqref{eq:opf-toy-density}.
(b) Optimum-path forest rooted at the local density maxima B and E; arrows
indicate predecessor assignments and node annotations show optimum-path costs.
Although the input graph is connected through $(C,D)$, the bridge does not
belong to the resulting forest under the stated tie-breaking convention.
Edge distances are not summed to compute the density-connectivity costs.
All values are rounded to three decimals.}
\label{fig:opf-theory-example}
\end{figure}

For a trivial path $\langle v\rangle$, and a path $\pi_u$ extended through
$(v,u)\in\mathcal E_k$, the density-connectivity path function is computed as follows:
\begin{equation}
\begin{aligned}
 f(\langle v\rangle)&=\rho(v)-\delta,\\
 f(\pi_u\cdot\langle u,v\rangle)&=
     \min\big\{f(\pi_u),\rho(v)\big\},
\end{aligned}
\label{eq:opf-path-function}
\end{equation}
where $\delta>0$ is a small tie-breaking offset. The OPF maximizes this
connectivity function, $C(v)=\max_{\pi_v} f(\pi_v)$, while retaining a
predecessor map $P(v)$. Each surviving trivial path is a root of the forest,
with its cost set to $\rho(v)$ after root selection; the predecessor links
define the trees $\mathcal T_1,\ldots,\mathcal T_K$. In particular, samples
with a high-cost route to the same density maximum belong to the same
unsupervised region. The precise estimator, choice of $k$, and plateau
handling are implementation-dependent; Figure~\ref{fig:opf-theory-example} below uses a simple
normalized kernel proxy to expose the connectivity calculation.

\paragraph{Toy example}
Consider the one-dimensional observations
$x_A=0$, $x_B=0.7$, $x_C=1.5$, $x_D=2.9$, $x_E=3.8$, and $x_F=4.5$.
For $k=2$, the symmetrized Euclidean nearest-neighbor graph is connected:
two triangles, $\{A,B,C\}$ and $\{D,E,F\}$, are joined by the edge
$(C,D)$ of weight $1.4$, as shown in
Figure~\ref{fig:opf-theory-example}(a). For the sake of clarity, consider the following
Gaussian neighborhood density function:
\begin{equation}
 \rho(v)=\frac{1}{2}\sum_{u\in N_2(v)}
           \exp\!\left(-\frac{w(u,v)^2}{2}\right),
 \label{eq:opf-toy-density}
\end{equation}
which is a density \emph{proxy}, not a claim about the kernel normalization
used in the experiments. It gives, to three decimal places, the following outcomes:
\begin{equation*}
\begin{aligned}
(\rho(A),\rho(B),\rho(C))&=(0.554,0.754,0.551),\\
(\rho(D),\rho(E),\rho(F))&=(0.521,0.725,0.530).
\end{aligned}
\end{equation*}
Consequently, $B$ and $E$ are the local density maxima and become roots.
For $\delta=10^{-3}$, the optimum path to $A$ has predecessor $B$ and cost
computed as follows:
\begin{equation}
 \begin{aligned}
 C(A)&=\min\{\rho(B),\rho(A)\}\\
     &=\min\{0.754,0.554\}=0.554,
 \end{aligned}
 \label{eq:opf-toy-cost}
\end{equation}
whereas $C(B)=\rho(B)=0.754$. The remaining predecessor--cost pairs are
$P(C)=B$, $C(C)=0.551$; $P(D)=E$, $C(D)=0.521$;
$P(F)=E$, $C(F)=0.530$; and $C(E)=0.725$.
The resulting forest in Figure~\ref{fig:opf-theory-example}(b) thus has two
trees \emph{even though the input graph is connected}, without adding or
summing edge distances. At the low-density bridge, the candidate path
$B\!\to\!C\!\to\!D$ ties with $E\!\to\!D$ at cost $\rho(D)$; the displayed
forest follows descending-cost propagation with stable predecessor retention
on ties. The actual OPF employed
below is fitted to image features and is not restricted to one-dimensional
data or to two clusters.

\subsection{Dynamic Sparse Training with RigL}\label{subsec:background-rigl}
Dynamic sparse training updates both the trainable weights and the positions
of active connections while keeping a prescribed parameter budget. RigL
implements this idea by periodically removing small-magnitude weights and
activating previously absent connections with large instantaneous gradients
\cite{evci2020rigging}. Let $\mathbf A_t\in\{0,1\}^{d\times m}$ be the
connectivity mask at update time $t$, and let
$\mathcal S_t=\{(i,j):A_{ij,t}=1\}$ denote its active support.
The superscript $c$ denotes the complement of the active support within the
set of all possible connections. Thus, $\mathcal S_t^c=\{(i,j):A_{ij,t}=0\}$
is the set of inactive connections at update time $t$.
Given a rewiring budget $r$, the procedure chooses a set of edges to remove,
$\mathcal P_t\subset\mathcal S_t$, using the smallest
$|W_{ij,t}|$ values. It then chooses an equal-sized set
$\mathcal G_t\subset\mathcal S_t^c$ of absent edges using the largest
$|\partial\mathcal L/\partial W_{ij}|$ values, where the gradient for growth
is evaluated with respect to potential connections even though ordinary
weight updates are restricted to the active ones. The support update is computed as follows:
\begin{equation}
 \mathcal S_{t+1}=
       (\mathcal S_t\setminus\mathcal P_t)\cup\mathcal G_t,
 \qquad |\mathcal P_t|=|\mathcal G_t|=r,
 \label{eq:rigl-support}
\end{equation}
so $|\mathcal S_{t+1}|=|\mathcal S_t|$. Newly activated weights are set to
zero before subsequent optimization. The original RigL formulation considers
sparse neural-network training more broadly; our method adapts this
prune--grow principle to CD-1 gradients and performs replacements separately
for each RBM hidden unit, thereby additionally preserving its incoming
degree. Importantly, RigL does not itself prescribe how a data-dependent
initial mask should be constructed: in OPF-RigL, that role belongs to OPF.

\subsection{Restricted Boltzmann Machines}\label{subsec:background-rbm}
A binary--binary restricted Boltzmann machine is an undirected energy-based
model with visible state $\mathbf v\in\{0,1\}^{d}$, hidden state
$\mathbf h\in\{0,1\}^{m}$, weights
$\mathbf W\in\mathbb R^{d\times m}$, and biases
$\mathbf b\in\mathbb R^d$ and $\mathbf c\in\mathbb R^m$.
When a binary mask $\mathbf A$ is imposed on the bipartite graph, its energy
and model distribution are computed as follows:
\begin{equation}
 \begin{aligned}
 E(\mathbf v,\mathbf h)&=
   -\mathbf v^\top(\mathbf W\odot\mathbf A)\mathbf h
   -\mathbf b^\top\mathbf v-\mathbf c^\top\mathbf h,\\
 p(\mathbf v,\mathbf h)&=
   Z^{-1}\exp\big\{-E(\mathbf v,\mathbf h)\big\},
 \end{aligned}
 \label{eq:energy}
\end{equation}
where $Z$ is the partition function. Bipartite conditional independence makes
the hidden and visible conditional probabilities factorizable, e.g.,
\begin{equation}
 p(h_j=1\mid\mathbf v)=
   \operatorname{sigmoid}\!\left(
     c_j+\sum_{i=1}^d v_iW_{ij}A_{ij}\right).
 \label{eq:rbm-conditionals}
\end{equation}
Contrastive divergence approximates the intractable likelihood gradient by
contrasting data-dependent and reconstructed states. In the proposed method,
one-step contrastive divergence (CD-1) supplies both ordinary active-weight
updates and, at scheduled rewiring events, the gradient scores used to rank
inactive candidate edges. The OPF regions determine where sparse connections
\emph{start}, while the RigL-inspired update determines how those connections
\emph{evolve} during RBM training.
\section{Proposed Method}\label{sec:method}
\begin{figure}[!htbp]
\centering
\includegraphics[width=\linewidth]{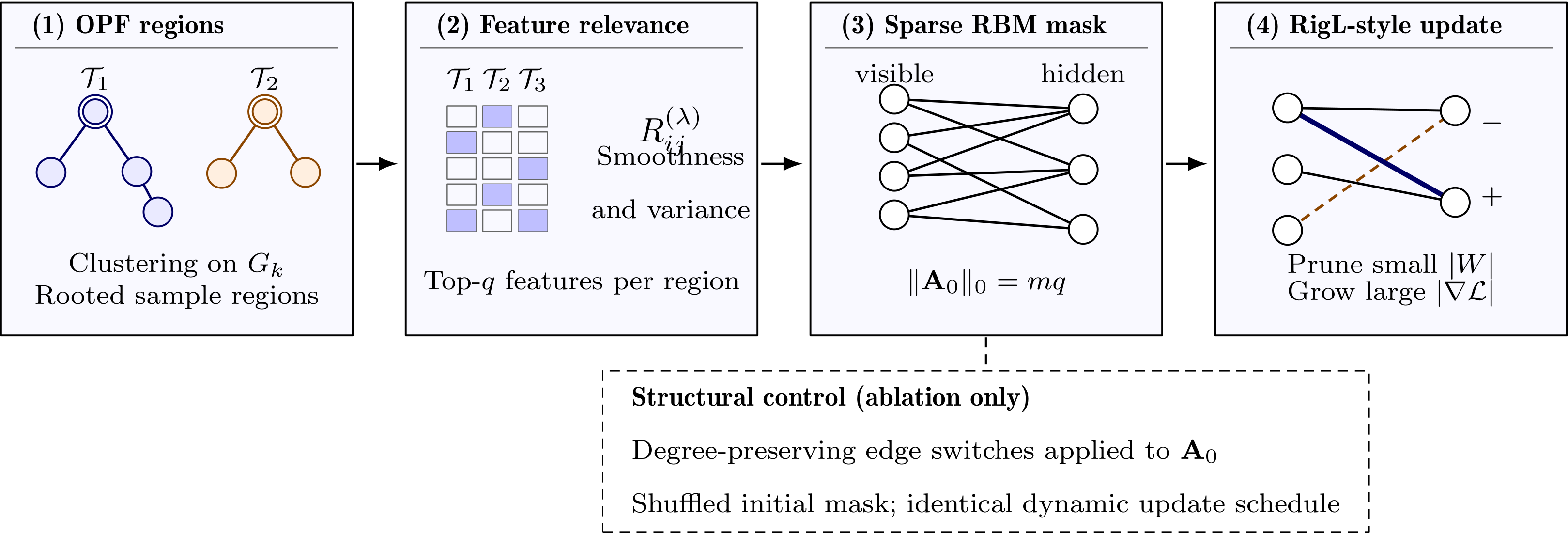}
\caption{Overview of OPF-RigL. (1) Unsupervised OPF partitions the training
samples into rooted regions. (2) Graph smoothness and regularized variance
produce region-specific feature scores. (3) The highest-ranked features
define the initial sparse RBM connectivity mask. (4) During CD-1 training,
RigL-inspired rewiring removes low-magnitude weights (thin dashed edge) and
adds high-gradient connections (thick edge), maintaining the edge budget.
The separate dashed box indicates the degree-preserving shuffled-mask
control evaluated only in the ablation experiments. Diagrams are schematic.}
\label{fig:opf-rigl-overview}
\end{figure}

Figure~\ref{fig:opf-rigl-overview} illustrates the proposed pipeline, from
unsupervised OPF region discovery and region-specific feature relevance to
sparse RBM initialization and dynamic connectivity adaptation. The figure also
distinguishes the separately evaluated degree-preserving structural control
from the steps of the proposed algorithm.

\subsection{Sparse RBM Configuration}
Following the masked RBM formulation in Equation~\eqref{eq:energy}, we use a binary
connectivity mask $\mathbf A\in\{0,1\}^{d\times m}$ and an unconstrained
weight matrix $\mathbf W$. Their elementwise product
$\widetilde{\mathbf W}=\mathbf W\odot\mathbf A$ specifies the active
visible--hidden interactions. The aim of the proposed initialization is to
choose the support of $\mathbf A$ using OPF-induced data regions, rather than
sampling the active edges uniformly at random.
Let $q$ denote the number of active connections from each hidden unit to the visible layer at initialization. All compared RigL-style networks use the same $q$, so the initial mask contains $\|\mathbf A\|_0=mq$ active connections in total. For the image datasets considered here, $d=784$, $m=128$, and $q=392$ (number of active connections per hidden unit), corresponding to $50{,}176$ active connections out of $100{,}352$ possible interactions. One-step contrastive divergence (CD-1) updates the weights and biases, with the weight update restricted to the active mask. In particular, the active-weight update is proportional to $\mathbf A\odot(\mathbf v_0^\top\mathbf p(\mathbf h\mid\mathbf v_0)-\mathbf v_1^\top\mathbf p(\mathbf h\mid\mathbf v_1))$, averaged over the minibatch.

\subsection{OPF Regions and Feature Relevance}
Unsupervised OPF is fitted to a dedicated subset $\mathcal X=\{\mathbf x_u\}_{u=1}^{n_0}$ of binarized training observations. The resulting forest induces rooted regions $\mathcal T_j$ with edge sets $\mathcal E_j$, $j=1,\ldots,K$. A proposed feature specific graph-smoothness term within each region is computed as follows:
\begin{equation}
 \scalebox{0.90}{$\displaystyle
 S_{ij}=\frac{1}{|\mathcal E_j|}\sum_{(u,v)\in\mathcal E_j}
 (x_{ui}-x_{vi})^2,\;
 R^{\prime}_{ij}=\exp\!\left(-\frac{S_{ij}}{\sigma_i^2+\epsilon}\right),$}
 \label{eq:struct-relevance}
\end{equation}
where $\sigma_i^2$ is the population variance of feature $i$ on $\mathcal X$.
The entries $S_{ij}$ form a matrix $\mathbf S\in\mathbb R^{d\times K}$ with
one row per visible feature and one column per OPF region.
Likewise, the entries $R^{\prime}_{ij}$ form a matrix
$\mathbf R^{\prime}\in\mathbb R^{d\times K}$ with the same row and column
indexing.\footnote{For a fixed feature $i$, smaller $S_{ij}$ indicates smaller
average squared differences along the edges of region $j$ and yields larger
$R^{\prime}_{ij}$, since the exponential in Equation~\eqref{eq:struct-relevance}
decreases with $S_{ij}$.}
Singleton regions use a global forest-edge statistic as a fallback for $S_{ij}$. Let $V_{ij}$ denote the empirical variance of visible feature $i$ across the observations in OPF region $\mathcal T_j$.
The entries $V_{ij}$ form a matrix $\mathbf V\in\mathbb R^{d\times K}$ with
one row per visible feature and one column per OPF region.
The second component is the shrinkage-regularized version of this regional variance:
\begin{equation}
 \widetilde V_{ij}=\omega_j V_{ij}+(1-\omega_j)\sigma_i^2,
 \quad \omega_j=\frac{\max(n_j-1,0)}{\max(n_j-1,0)+\tau},
 \label{eq:variance}
\end{equation}
where $n_j$ is the number of observations in region $j$ and $\tau>0$. This regularization guards against unreliable variance estimates in small OPF regions.

For interior mixture parameters $0<\lambda<1$, define the combined relevance
\begin{equation}
 R_{ij}^{(\lambda)}=(1-\lambda)\mathcal N_j(R^{\prime}_{ij})
 +\lambda\mathcal N_j(\widetilde V_{ij}),
 \label{eq:relevance}
\end{equation}
where $\mathcal N_j$ denotes within-region min--max normalization across visible features. At the endpoints $\lambda\in\{0,1\}$, the original raw component is used to retain compatibility with the historical OPF masks. The model selects the $q$ largest-relevance visible features for each hidden unit, with deterministic feature-index tie breaking. Hidden units are assigned to selected regions using a uniform allocation; when $K>m$, the $m$ largest regions are retained for the mask-construction stage. Units assigned to the same region share its initial binary mask but have independently trained weights.

\subsection{Dynamic Adaptation of OPF-Initialized Connections}
After constructing the OPF-derived initialization $\mathbf A_0$, we adapt the active graph through an RBM-specific implementation inspired by RigL \cite{evci2020rigging}. Every five epochs, excluding the final ten epochs, each hidden unit prunes a fraction of its smallest-magnitude active weights and activates the same number of currently inactive visible connections with the largest absolute CD-1 gradients. Regrown weights are initialized to zero. This preserves each hidden unit's degree and the total connection count throughout training. The dense gradient used for growth is accumulated over the training subset, while regular CD-1 learning updates only active connections. The target rewiring fraction is $1\%$. The resulting procedure is denoted \emph{OPF-RigL}; randomly initialized RigL follows the identical update mechanism and schedule.

\subsection{Degree-Preserving Randomized Control}\label{subsec:null}
To distinguish an informative edge arrangement from the degree sequences themselves, we construct a randomized control starting from the OPF mask. A valid bipartite double-edge switch replaces existing edges $(i,a)$ and $(j,b)$ with $(i,b)$ and $(j,a)$, provided the replacement edges are absent. Repeating valid switches disrupts the OPF-specific pairing while preserving the degrees of every visible and hidden node. The resulting \emph{OPF-Shuffled-RigL} control is trained with exactly the same dynamic adaptation, data split, and random seed as OPF-RigL. At the main budget of $q=392$, each seed uses $100{,}352$ successful degree-preserving switches. Because even a randomized graph can retain some original edges by chance, retention is recorded separately and is not interpreted as a measure of learned edge importance.
\section{Experimental evaluation}\label{sec:experiments}
\subsection{Datasets, Protocol, and Comparison Methods}
The study uses binarized MNIST, Fashion-MNIST, and EMNIST Balanced, with $784$ visible units and $128$ hidden units. The main structural analysis draws $2{,}000$ topology-training examples and a disjoint $2{,}000$-example validation subset for each of ten random seeds ($42$--$51$). The remaining experiment configurations use the prescribed training subsets while retaining the seeded split. We evaluate on the official held-out test partitions (10,000 observations for MNIST and Fashion-MNIST; 18,800 for EMNIST Balanced), without using test observations to choose OPF settings. All three datasets use 100 training epochs, minibatches of 128, CD-1, a learning rate of 0.01, and $50\%$ initial visible--hidden connectivity.

The OPF neighborhood parameter is selected from $k\in\{10,15,20,25,30\}$ and the relevance mixture from $\lambda\in\{0,0.25,0.4,0.5,0.6,0.75,1\}$ using validation reconstruction BCE. Selection candidates are evaluated for 30 epochs. The shrinkage coefficient in Equation~\eqref{eq:variance} is $\tau=10$. RigL-based models remove and regrow approximately $1\%$ of the active edges every five epochs, with no rewiring during the last ten epochs. Every model is assigned the same initial $50{,}176$ active-edge budget. The OPF and RigL implementations use Python/PyTorch, with two CPU intra-operation threads configured by default; seeds and model runs are executed sequentially.

We compare (i) \emph{RigL}, with random initial connectivity; (ii) \emph{OPF-RigL}, with the proposed OPF-based mask; (iii) \emph{OPF-Shuffled-RigL}, using the degree-preserving structural null in Section~\ref{subsec:null}; and (iv) \emph{NCG}, the network-connectivity-gradient baseline of de Oliveira and Figueiredo \cite{deOliveira2025NCG}, run through an adapter to the authors' original C++ implementation. The NCG comparison matches initial density, training subset, seed, epoch count, and minibatch size, but is \emph{not} identical in optimization dynamics: NCG learns connectivity through its own update and may change the total number of active edges. NCG's final density is therefore measured and reported instead of being assumed equal to that of the RigL-based models.

Test reconstruction mean squared error (MSE) and binary cross-entropy (BCE) are calculated from reconstructed visible probabilities; lower values are preferable. Pseudo-log-likelihood (PLL), estimated through a fixed eight-bit-flip protocol, provides an additional energy-based criterion, for which higher values (less negative scores) are better. These three measurements are not interchangeable: reconstruction fidelity is not equivalent to exact generative likelihood. Reported summary statistics are means over ten paired seeds. Pairwise performance counts and differences use the same seed for both models.

\subsection{Main Reconstruction and Pseudo-Likelihood Results}\label{subsec:main-results}
\begin{table*}[t]
\centering
\setlength{\tabcolsep}{3pt}
\caption{Held-out test performance with $n=2{,}000$ training examples, ten paired seeds, and $50\%$ initial connectivity. Each entry is the seed mean. Lower MSE/BCE and higher PLL are better. NCG changes its sparsity during training.}
\label{tab:main-results}
\begin{tabular}{llrrr}
\toprule
Dataset & Method & MSE $\downarrow$ & BCE $\downarrow$ & PLL $\uparrow$\\
\midrule
MNIST & RigL & 0.056863 & 0.183161 & $-150.144$\\
 & OPF-Shuffled-RigL & 0.055400 & 0.179668 & $-147.922$\\
 & OPF-RigL & 0.053712 & 0.173460 & $-142.704$\\
 & \textbf{NCG} & \textbf{0.043080} & \textbf{0.140911} & $\mathbf{-137.814}$\\
\midrule
Fashion-MNIST & RigL & 0.099255 & 0.313158 & $-248.581$\\
 & OPF-Shuffled-RigL & 0.096321 & 0.307802 & $-244.799$\\
 & \textbf{OPF-RigL} & 0.094347 & 0.300337 & $\mathbf{-238.479}$\\
 & NCG & \textbf{0.093681} & \textbf{0.297927} & $-252.116$\\
\midrule
EMNIST Balanced & RigL & 0.073442 & 0.236267 & $-193.029$\\
 & OPF-Shuffled-RigL & 0.073392 & 0.236382 & $-193.188$\\
 & OPF-RigL & 0.070314 & 0.225745 & $\mathbf{-184.505}$\\
 & \textbf{NCG} & \textbf{0.062353} & \textbf{0.200898} & $-188.336$\\
\bottomrule
\end{tabular}
\end{table*}

Table~\ref{tab:main-results} shows that OPF-RigL consistently improves over randomly initialized RigL in the data-limited setting. Relative MSE reductions are $5.54\%$ on MNIST, $4.95\%$ on Fashion-MNIST, and $4.26\%$ on EMNIST Balanced. OPF-RigL also yields lower BCE and higher PLL on each dataset, winning all ten paired seed comparisons on each of the three metrics for each dataset.

The NCG comparison provides an important counterpoint: NCG achieves the smallest MSE and BCE on every dataset, with particularly large margins on MNIST and EMNIST Balanced. However, on Fashion-MNIST and EMNIST Balanced, OPF-RigL achieves higher PLL than NCG in all ten paired seeds. Thus, the available evidence supports OPF-based initialization as a consistently beneficial intervention relative to the matched RigL update, but not as a method that dominates the strongest alternative connectivity-learning algorithm on every evaluation criterion.

\subsection{Does the Specific Initial Edge Arrangement Matter?}
The shuffled-mask control retains the complete visible- and hidden-unit degree sequences of the OPF-derived initialization while replacing its actual edge arrangement. In the $2{,}000$-sample experiments, OPF-RigL decreases MSE relative to OPF-Shuffled-RigL by $3.05\%$, $2.05\%$, and $4.19\%$ on MNIST, Fashion-MNIST, and EMNIST Balanced, respectively. The same favorable ordering holds for BCE and PLL: there are 30 of 30 paired wins for each metric across the three datasets. The corresponding paired MSE differences (shuffled minus OPF) are $0.001688$, $0.001975$, and $0.003078$, respectively; their bootstrap $95\%$ confidence intervals exclude zero in every case.

Each structural-null topology was generated using $100{,}352$ valid degree-preserving edge switches. The percentage of original OPF connections retained after shuffling varied by seed and dataset, confirming that the control changed edge placement without modifying initial node degrees. Because the subsequent RigL update itself alters visible-node degrees, the ablation tests a property of the \emph{initial} masks, not a permanent constraint on the complete graph trajectories. Nevertheless, it is stronger evidence for a structural initialization effect than a simple comparison against a fully random initial mask.

\subsection{Training-Set Size and Data-Regime Dependence}
\begin{table}[t]
\centering
\caption{Reconstruction MSE versus training-set size for MNIST, Fashion-MNIST, and EMNIST Balanced (ten seeds, means).}
\label{tab:scaling}
\begin{tabular}{llrr}
\toprule
Dataset & $n$ & RigL & OPF-RigL\\
\midrule
MNIST & 2,000 & 0.056863 & \textbf{0.053712}\\
 & 4,000 & 0.044791 & \textbf{0.044479}\\
 & 10,000 & \textbf{0.033383} & 0.034302\\
\midrule
Fashion-MNIST & 2,000 & 0.099255 & \textbf{0.094347}\\
 & 4,000 & 0.084429 & \textbf{0.081844}\\
 & 10,000 & 0.067219 & \textbf{0.066580}\\
\midrule
EMNIST Balanced & 2,000 & 0.073442 & \textbf{0.070314}\\
 & 4,000 & 0.057065 & \textbf{0.056760}\\
 & 10,000 & \textbf{0.042701} & 0.043318\\
\bottomrule
\end{tabular}
\end{table}

Increasing the training sample size reduces reconstruction error for both initializations (Table~\ref{tab:scaling}), while the relative advantage of OPF-RigL often shrinks. At 10,000 training samples, RigL achieves lower MSE on MNIST and EMNIST Balanced, while OPF-RigL retains a small advantage on Fashion-MNIST. This behavior is compatible with the interpretation that a graph-informed initial mask is more valuable when the learner has limited gradient information with which to reorganize a random graph. These observations do not establish a universal critical sample size or guarantee superiority in other datasets and parameter regimes.

\subsection{Effect of the Clustering Method on RBM Initialization}\label{subsec:cluster-method}
To assess how the partition affects RBM initialization, we consider
$K$-means, spectral clustering, and OPF using the same training examples
and the same number of groups $K$ for each dataset and seed. We fix
$n=2{,}000$ and $q=392$, with a disjoint validation set of $2{,}000$
examples and $128$ hidden units. The OPF configuration sets the reference
number of groups $K$ on each dataset and seed. It reuses the validation
selection of $k\in\{10,15,20,25,30\}$ and
$\lambda\in\{0,0.25,0.4,0.5,0.6,0.75,1\}$ described above. If $K>128$,
we retain the $128$ largest groups for mask construction. Hidden units
are allocated uniformly across the retained groups. Each initialization
is trained for $100$ epochs with CD-1, minibatches of $128$, a learning
rate of $0.01$, and a cumulative rewiring quota. At scheduled update
$u$, each hidden unit rewires
$\lfloor 0.01qu\rfloor-\lfloor 0.01q(u-1)\rfloor$ connections.
Updates are scheduled every five epochs through epoch $90$.

$K$-means uses squared Euclidean distances, $K$-means++ initialization,
Lloyd updates, ten restarts, at most $300$ iterations per restart, and a
relative tolerance of $10^{-4}$. Spectral clustering uses the normalized
graph Laplacian with ARPACK and automatic eigensolver tolerance, embeds
the data using $K$ eigenvectors, and assigns labels by $K$-means with
ten restarts. Both methods use the paired run seed for random
initialization. Regional feature variance uses shrinkage $\tau=10$,
and the structural score uses $\epsilon=10^{-8}$.

The graph-smoothness term in Equation~\eqref{eq:struct-relevance} depends
on both the group assignments and the edges used to measure feature
variation within each group. OPF provides predecessor edges, whereas
$K$-means provides only a partition. Giving each method a different
edge construction would therefore confound the effect of the partition
with the effect of the edge set. To control this, we construct one
symmetrized Euclidean $k$-nearest-neighbor graph on the training examples
for each dataset and seed, using the $k$ selected for OPF. For each
partition, $S_{ij}$ averages the squared differences of feature $i$ over
graph edges with both endpoints in group $j$. For any group with no
internal edges, we use the corresponding whole-graph average. Spectral
clustering uses the adjacency of this same graph as its affinity matrix.

We compute regional variance and combined relevance with the same rules
and the same $\lambda$ across the three partitions. The original OPF-RigL
initialization, which scores features using OPF predecessor edges, serves
as a fourth reference under the same training schedule. Comparing the
three partitions on the common graph measures their effect under a shared
scoring rule. Comparing the two OPF variants holds the partition fixed
and assesses the effect of the predecessor edges.

We also consider DBSCAN~\cite{ester1996dbscan} as a complementary density-based baseline with
an unconstrained number of groups. We use Euclidean distance and search
\texttt{min\_samples} in $\{3,5,10,15\}$. For each value $m$, the radius
candidates are the distinct positive empirical quantiles at probabilities
$0.10$, $0.25$, $0.40$, $0.55$, $0.70$, $0.85$, and $0.95$ of the distances
to the $m$th neighbor in the training subset, counting each query point
itself. We use the nearest empirical quantile and add $10^{-10}$ to
include neighbors at the radius within numerical precision. We omit
candidates with fewer than two groups and select the remaining candidate
with the lowest validation BCE after $30$ epochs of fixed-mask CD-1
training. Ties are resolved by lower noise fraction, then smaller $m$
and smaller radius. We reuse the same graph and $\lambda$ as for the other
partitions. Points labeled as noise are excluded from the regions used
to build the initial mask. All training points still contribute to the
global scoring statistics and to RBM training. For DBSCAN we report both
the number of groups and the fraction labeled as noise.

\begin{table}[t]
\centering
\caption{Test pseudo-log-likelihood (PLL) for the MNIST clustering pilot
with $n=2{,}000$, $q=392$, and seed $42$. All initializations use the same
RigL-style training rule. Higher PLL is better.}
\label{tab:clustering-pilot}
\begin{tabular}{lr}
\toprule
Initialization & PLL $\uparrow$\\
\midrule
OPF (common graph) & $\boldsymbol{-141.689}$\\
OPF (forest edges) & $-142.095$\\
DBSCAN & $-143.769$\\
Spectral clustering & $-154.920$\\
$K$-means & $-157.683$\\
\bottomrule
\end{tabular}
\end{table}

In the MNIST pilot, the OPF partition yielded the highest PLL under the
common graph, followed by the original forest-based OPF initialization
(Table~\ref{tab:clustering-pilot}). The selected DBSCAN configuration
($\varepsilon_{\mathrm{DBSCAN}}\approx7.681$ and
\texttt{min\_samples}$=3$) identified $15$ groups and labeled $36\%$ of
the training samples as noise. Its PLL was close to that of forest-based
OPF-RigL and higher than those of spectral clustering and $K$-means.
These results describe a single seed and do not establish the ranking
across seeds or datasets.

\subsection{Observed Training Times and Density Evolution}\label{subsec:times}
\noindent\begin{minipage}{\linewidth}
\centering
\setlength{\tabcolsep}{2pt}
\captionof{table}{Mean observed wall-clock training time in seconds across ten seeds at $n=2{,}000$. Final density is reported for NCG. PyTorch and C++ timings are descriptive measurements of different implementations, not an isolated algorithmic speed benchmark. The OPF construction and hyperparameter-search costs are excluded from the OPF-RigL training-loop measurement.}
\label{tab:times}
\newcommand{\opfTimingTabular}{%
\begin{tabular}{lrrrrr}
\toprule
Dataset & RigL & OPF-RigL & Shuffled-RigL & NCG & Final density\\
\midrule
MNIST & 1.69 & 1.58 & 1.79 & 38.54 & $47.74\%$\\
Fashion-MNIST & 1.84 & 1.83 & 1.78 & 39.28 & $48.00\%$\\
EMNIST Balanced & 1.81 & 1.87 & 1.83 & 44.05 & $47.29\%$\\
\bottomrule
\end{tabular}%
}
\opfTimingTabular
\end{minipage}

Table~\ref{tab:times} reports training-loop times recorded by the respective experimental drivers. The PyTorch measurements include per-epoch validation, while the NCG measurement uses an external compiled C++ training executable and includes process invocation. NCG was compiled with optimization enabled; its numerical kernels, update mechanics, and final graph density differ from those of PyTorch. Consequently, the observed time ratio must not be interpreted as a controlled comparison of computational complexity or of implementation quality. A full end-to-end runtime accounting for OPF construction, selection over $k$ and $\lambda$, execution environment, and identical measurement boundaries remains necessary before making efficiency claims.
\section{Discussion and limitations}\label{sec:discussion}
The present experiments separate two explanations for the utility of graph-informed sparse initialization. First, OPF-RigL outperforms the same RigL-style update initialized with a random mask under a fixed edge budget, which is consistent with a useful inductive bias at the beginning of training. Second, the degree-preserving control performs worse than the original OPF arrangement despite identical initial row and column degree sequences. This latter result is the more specific structural contribution: the identities of the visible--hidden pairs matter, beyond the number of connections incident to each node.

At matched initial density, NCG achieved lower reconstruction MSE and
BCE on all three datasets, while OPF-RigL achieved higher PLL on
Fashion-MNIST and EMNIST Balanced. NCG can change its edge count
during training, so comparisons at matched initial density may involve
different final budgets.

The MNIST clustering pilot separates two choices in constructing the mask.
Under the common $k$-NN graph, the OPF partition achieved a PLL of
$-141.689$, ahead of DBSCAN ($-143.769$), spectral clustering ($-154.920$),
and $K$-means ($-157.683$). With the partition held fixed, the common-graph
OPF variant attained slightly higher PLL than the original forest-edge
variant ($-142.095$) in this run. This suggests that the partition can
contribute to the gain when relevance is computed on shared edges.
DBSCAN returned $15$ groups and labeled $36\%$ of training samples as
noise, so its comparison also reflects differences in group count and
sample coverage. The pilot uses one seed on one dataset, and repetition
across seeds and datasets is needed to assess the stability of this
ranking.

This study has some limitations. The experiments use 128 hidden units and $50\%$ initial density, limiting conclusions about scalability and performance at lower densities. Binarization removes grayscale information, and the three benchmarks contain relatively small, structured images. Although ten paired seeds and a degree-preserving null provide useful controls, the test datasets were used during iterative method development, so the reported confidence intervals should be viewed as descriptive rather than a substitute for independent external confirmation. In addition, the reported NCG density evolves during training, and implementation-level timing differences prevent a causal inference about speed. Future work should investigate larger inputs, lower initial densities, additional energy-based measures, generation quality, and end-to-end OPF preprocessing time, while separating topology-selection cost from subsequent RBM updates.
\section{Conclusion}\label{sec:conclusion}
We examined whether an initial sparse RBM topology derived from Optimum-Path Forest regions provides an advantage when the network is subsequently trained with dynamic rewiring. Across MNIST, Fashion-MNIST, and EMNIST Balanced, OPF-RigL improved reconstruction MSE over randomly initialized RigL by 5.54\%, 4.95\%, and 4.26\%, respectively, in the 2,000-example setting. A degree-preserving shuffled control showed that these gains cannot be explained solely by the initial visible- or hidden-node degree sequences: OPF-RigL won all 30 paired seed--dataset comparisons on MSE, BCE, and PLL.

NCG achieved lower reconstruction error on all three datasets, while
OPF-RigL achieved higher PLL on Fashion-MNIST and EMNIST Balanced.
The methods started at the same density, and NCG can change its edge
count during training.

In the single-seed MNIST pilot, the OPF partition achieved the highest
PLL among the clustering-based initializations when scored on the
common $k$-NN graph. The original forest-edge variant followed closely,
ahead of DBSCAN, spectral clustering, and $K$-means. Together, the
experiments show that the arrangement of initial connections can
improve dynamically sparse RBMs and that the observed advantage depends
on the evaluation metric and the connectivity-learning
method.
\section*{Acknowledgments}
The author gratefully acknowledges support from the S\~ao Paulo Research
Foundation (FAPESP) under grants 2024/01132-2, 2023/14427-8, and
2025/07171-2, and from the Brazilian National Council for Scientific
and Technological Development (CNPq) under grant 308529/2021-9.

\section*{Generative AI disclosure}
The author used ChatGPT (OpenAI) for grammatical review and to help write
the TikZ code for the figures. The author reviewed and edited the resulting
content and takes full responsibility for the article.

\bibliographystyle{elsarticle-num}
\bibliography{references}
\end{document}